\documentclass[conference]{IEEEtran}
\usepackage{cite}
\usepackage{amsmath,amssymb,amsfonts}
\usepackage{algorithmic}
\usepackage{graphicx}
\usepackage[caption=false,font=footnotesize]{subfig}
\usepackage{textcomp}
\usepackage[table]{xcolor}
\usepackage{arydshln}  
\newcommand{\B}[1]{\textbf{#1}}  
\usepackage{multirow}
\usepackage{booktabs}
\def\BibTeX{{\rm B\kern-.05em{\sc i\kern-.025em b}\kern-.08em
T\kern-.1667em\lower.7ex\hbox{E}\kern-.125emX}}

\begin{document}

\title{Resting-State NMF Suppression for Unsupervised Eigenvector-based MI Onset Detection in EEG}


\author{
\IEEEauthorblockN{
Aadhar Gupta\IEEEauthorrefmark{1},
Jyoti Maheshwari\IEEEauthorrefmark{2},
Tapan K. Gandhi\IEEEauthorrefmark{1}
}
\IEEEauthorblockA{
\IEEEauthorrefmark{1}Neurocomputing Lab, Department of Electrical Engineering,
Indian Institute of Technology Delhi, Delhi, India
}
\IEEEauthorblockA{
\IEEEauthorrefmark{2}Department of Electronics and Communication,
Nirma University, Ahmedabad, Gujarat, India
}
\IEEEauthorblockA{
aadhar.innovate@gmail.com,
jyoti.maheshwari12@gmail.com,
tgandhi@ee.iitd.ac.in
}
}

\maketitle


\begin{abstract}
Asynchronous brain-controlled prostheses require continuous detection of
motor-intention onset rather than retrospective trial-wise classification.
Invariant-subspace principal-angle~(PA) tracking registers such transitions in
EEG but is masked by persistent resting-state background activity. A
subject-specific Non-Negative Matrix Factorization~(NMF) basis learned from
resting EEG estimates this background, which is subtracted from event-related
epochs before PA examines the residual, to enhance the signal quality by highlighting subtle relevant patterns. 
Over nine subjects and 144 trials per subject, varying the NMF rank yielded a
non-monotonic response, rank $K=2$ affording the strongest enhancement in both, mu and beta bands.
 Mu-band PA-Signal-to-Noise Ratio~(PA-SNR) increased to 9.23$\times$~(19.3\,dB),
a 49\% gain over the no-NMF baseline, registering a 63\% gain in the beta
band as well. Temporal alignment between PA peaks and mu-band ERD advanced from
53.0\% to 64.9\%. Mu-band local prominence and Hoyer sparsity increased by 151\% and 39\%, respectively, showing that suprathreshold peaks grew more sharply isolated, reducing clutter and, improving the ease and reliability of the detected peaks.
The gains held for all nine subjects (Wilcoxon $p=0.002$), indicating that
background suppression heightens transition saliency and physiological grounding
together. The enhancement-optimal rank was consistent with resting-state spectral dimensionality in 7 of 9 subjects (effective rank, mu-band; variance rule, beta-band), an exploratory indication that the rank may be set from rest alone where labeled calibration is impractical.
 Being label-free, computationally lightweight, and
interpretable, the proposed framework is a promising candidate for onset detection in BCI and prosthetic systems, pending online validation. The presented NMF principle may benefit wider EEG settings where suppressing background activity accentuates
task-relevant neural dynamics.
\end{abstract}


\section{Introduction}

Brain-computer interfaces (BCIs) couple neural activity to external devices in
the service of assistive neurotechnology, rehabilitation, and human--machine
interaction \cite{b1,b2}. During motor imagery (MI), a voluntary movement is
rehearsed mentally without execution, modulating sensorimotor rhythms by way of
event-related desynchronization and synchronization (ERD/ERS), chiefly within the
mu (8--12\,Hz) and beta (13--30\,Hz) bands \cite{b3}. EEG endures as the modality
most favoured for MI-BCIs, being non-invasive, portable, and temporally
precise \cite{b1}.

Discerning motor intention from scalp EEG endures as a \textbf{fundamental
challenge}. MI modulations are \textbf{weak and transient}, lodged within
dominant spontaneous oscillations and nonstationary background activity
\cite{b4}. This is most acute for real-time asynchronous BCIs, where the
aim is \textbf{not to classify a completed trial but to detect \textit{when} the
neural state first transitions toward motor intention}. Persistent resting-state
oscillations thereupon veil the covariance-structure changes that herald MI onset.

Established preprocessing is \textbf{not suited to continuous unsupervised
MI-onset detection} in lightweight real-time settings: CSP presupposes labeled
calibration and targets trial-wise classification \cite{b5,b6}, ICA postulates a
source independence breached for correlated EEG sources \cite{b7}, and deep
learning exacts large labeled corpora while offering scant interpretability
\cite{b8}. NMF furnishes additive, parts-based, physically
interpretable components \cite{b17} and has been enlisted for MI-EEG in feature
extraction and supervised classification \cite{b9,b10,b11,b12}, though \textbf{prior
work dwells on discriminative feature engineering from task-recorded
data}. The present study instead casts NMF as a \textbf{subject-specific
resting-state background model}, learning a basis from rest alone to
estimate and subtract persistent oscillatory structure from event-related epochs,
enriching the residual in task-relevant dynamics.

In parallel, invariant-subspace principal-angle (PA) methods trace
temporal changes in EEG covariance structure without supervised training
\cite{b13,b14}. Maheshwari et al.\ \cite{b13} register brain-state transitions by
monitoring the principal angle between invariant subspaces of consecutive
correlation-matrix windows, validated on visual-state and finger-tapping
paradigms. A concurrent label-free PA tracker for motor imagery \cite{banon}
operates on raw EEG, where persistent background oscillations can mask the weak,
short-lived transitions of imagined movement. \textbf{The present study therefore
poses a different question}, namely whether a subject-specific resting-state NMF
front end can suppress that background structure and so heighten the saliency and
physiological grounding of PA-based MI-onset detection.

The contributions are threefold. First, \textbf{a resting-state NMF
background-suppression framework is introduced} for amplifying latent MI
\textit{transition dynamics}, set apart from prior NMF-for-classification work
\cite{b9,b10,b11,b12}. Second, \textbf{a systematic rank evaluation
($K=0$--$6$, 144 trials, 9 subjects) is conducted}, delineating a
non-monotonic optimum and an unforeseen $K=1$ degradation together with its
mechanistic account, substantiated subject-wise by heat maps, the optimal rank proving consistent with resting-state spectra without labeled trials. Third, \textbf{enhanced PA
peaks are shown to be more salient, more sharply isolated, and more physiologically
grounded}, transition saliency rising 49\% in the mu band and 63\% in the beta band
at the optimal rank while temporal coincidence with genuine mu-band ERD climbs from
53.0\% to 64.9\%, so suppression betters detection quality without warping the
sensorimotor response. Unlike prior NMF-for-MI work \cite{b9,b10,b11,b12}, the
framework trains only on resting-state data and dispenses with MI-labeled data.

\section{Methodology}

The pipeline comprises preprocessing, subject-specific resting-state NMF
background modelling, residual EEG construction, and invariant-subspace transition
tracking, intended to heighten the \textit{saliency} of latent MI-related
transitions rather than to classify trials. The no-NMF PA tracker serves only as the
$K=0$ reference detector; the contribution lies in learning a resting-state NMF
basis, subtracting the estimated background from event-related epochs, and
evaluating how the residual reshapes PA saliency, PA--ERD alignment, and
rank-dependent onset quality.

\begin{figure}[!ht]
\centering
\includegraphics[width=\columnwidth]{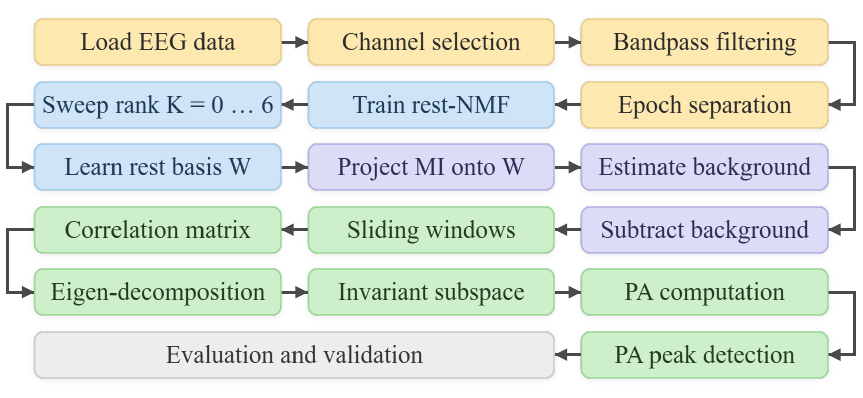}
\caption{Pipeline overview: sequential stages from EEG preprocessing
to PA-based transition detection (yellow: preprocessing; blue: NMF
background modelling; green: eigenvector-based transition tracking;
grey: evaluation).}
\label{fig:blockdiag}
\end{figure}

\subsection{Dataset and Preprocessing}

Experiments drew on BCI Competition IV Dataset~2a \cite{b15} (9 subjects, cue-based
MI). Analysis was confined to left- and right-hand MI, yielding 144 trials per
subject. Seven sensorimotor channels (C5, C3, C1, Cz, C2, C4, C6) straddling
bilateral motor cortex were retained. A fourth-order Butterworth bandpass was
imposed independently in the mu (8--12\,Hz) and beta (13--30\,Hz) bands. Epochs
extended from $-2.0$ to $+6.0$\,s about the MI cue (2000 samples at 250\,Hz). For each
subject, 60\,s of low-MI-activity EEG from the artifact-evaluation segment
preceding the cued runs trained the NMF background model. NMF was applied to the
non-negative band-limited power envelope, each input matrix displaced by its global
minimum plus $\varepsilon=2.2\!\times\!10^{-16}$ to satisfy non-negativity for
the multiplicative-update algorithm.

\subsection{Resting-State NMF Background Modeling}

For each subject and band, resting-state EEG is cast as
$\mathbf{X}_{r} \in \mathbb{R}_{+}^{C \times T_r}$ ($C=7$, $T_r$ resting
samples). NMF factorises it as in Eq.~\eqref{eq:nmf}, wherein $K$ is the rank and
the columns of $\mathbf{W}$ are subject-specific background oscillatory patterns:

\begin{equation}
\mathbf{X}_{r} \approx \mathbf{W}\mathbf{H}, \quad
\mathbf{W} \in \mathbb{R}_{+}^{C \times K},\;
\mathbf{H} \in \mathbb{R}_{+}^{K \times T_r}
\label{eq:nmf}
\end{equation}

Training draws on \textit{only resting-state EEG}, with no MI-labeled samples,
rendering the pipeline fully unsupervised. A rank evaluation $K \in \{0,\ldots,6\}$ was
carried out ($K=0$, no-NMF baseline). NMF was solved by the Lee--Seung
multiplicative-update algorithm \cite{lee2001,lin2007}, which secures
non-negativity at every iteration and is customary at this scale \cite{gillis2020}.
Since multiplicative updates are initialisation-sensitive and may settle into
disparate local minima \cite{lin2007}, five random initialisations with fixed
seeds were run independently for each $K\!\geq\!1$, each carried through the full
pipeline with only the resulting scalar metrics averaged and bases never combined,
whereas $K=0$ requires no NMF and was evaluated once. Convergence rested on the relative change in the Frobenius residual
$\|\mathbf{X}-\mathbf{W}\mathbf{H}\|_F$, halting at tolerance $10^{-4}$ or 200
iterations. With $C=7$, $K\!\in\!\{1,\ldots,6\}$ spans all nonzero sub-full-rank
models. At $K=7$ the basis is square and full-rank, so it spans the whole channel space and
the residual collapses, $\mathbf{X}_{\mathrm{res}}\!\rightarrow\!\mathbf{0}$. This collapse was verified
for all nine subjects and five initialisations (PDR$=0$, PA-SNR$=1.0\times$).
Ranks $K>7$ are ruled out since rank cannot exceed channel count, so evaluation is
confined to sub-full-rank decompositions ($K\!\leq\!6$) that preserve nontrivial
MI-relevant residuals.

\subsection{Residual EEG Construction}

For an event-related MI epoch $\mathbf{X}_{e}$ (band-limited power envelope), the
background is estimated by fixed-dictionary projection onto the resting basis
$\mathbf{W}$ through the Moore--Penrose pseudo-inverse, demanding no re-optimisation
on MI data. Once $\mathbf{W}$ is learned offline, online processing collapses to
projection and subtraction, Eqs.~\eqref{eq:proj}--\eqref{eq:resid}:

\begin{equation}
\hat{\mathbf{H}}_{e} = \mathbf{W}^{\dagger}\mathbf{X}_{e}, \quad
\hat{\mathbf{X}}_{\mathrm{bg}} = \mathbf{W}\max(\hat{\mathbf{H}}_{e},0)
\label{eq:proj}
\end{equation}
\begin{equation}
\mathbf{X}_{\mathrm{res}} = \mathbf{X}_{e} - \hat{\mathbf{X}}_{\mathrm{bg}}
\label{eq:resid}
\end{equation}

The coefficients are obtained by linear least squares and may be signed, but the
background is reconstructed from their non-negative part only, so
$\mathbf{X}_{\mathrm{res}}$ is not the orthogonal projection
$(\mathbf{I}-\mathbf{W}\mathbf{W}^{\dagger})\mathbf{X}_{e}$ and the operator is
nonlinear; non-negativity is thus enforced at projection as well as during basis
learning. The residual conveys MI-relevant signed deviations, and the
NMF stage aims at background removal rather than reconstruction of
$\mathbf{X}_{e}$, thereby preserving MI-relevant dynamics for PA tracking.

\begin{figure}[!t]
\centering
\subfloat[]{\includegraphics[width=\columnwidth]{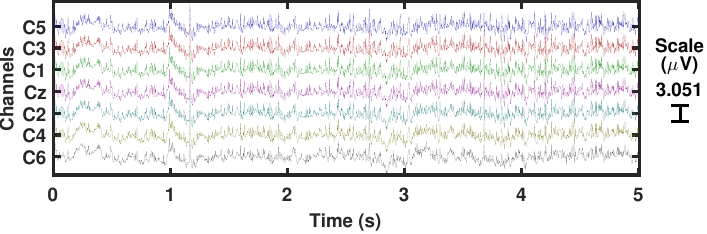}%
\label{fig:nmf_decomp_event}}\\
\subfloat[]{\includegraphics[width=\columnwidth]{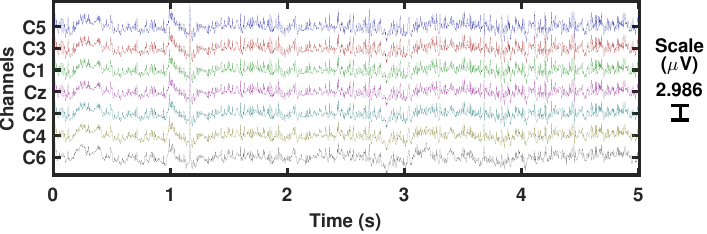}%
\label{fig:nmf_decomp_rest}}\\
\subfloat[]{\includegraphics[width=\columnwidth]{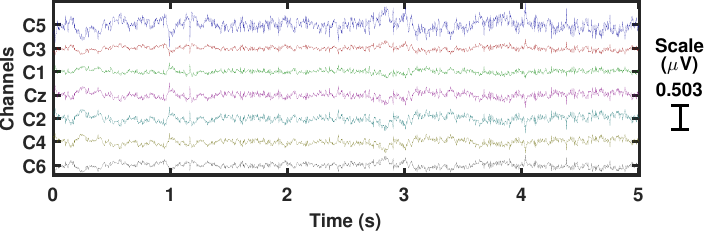}%
\label{fig:nmf_decomp_task}}
\caption{Time-domain view of resting-state NMF background suppression on a
representative motor-imagery epoch (first 5\,s, seven sensorimotor channels).
Subfigure (a) depicts the recorded event-related EEG, (b) depicts the
resting-background contribution reconstructed from the resting NMF basis by the
projection of Eq.~\eqref{eq:proj}, and (c) depicts the residual left after its
subtraction in Eq.~\eqref{eq:resid}. The amplitude scale falls from $3.051$ and
$2.986\,\mu$V in (a) and (b) to $0.503\,\mu$V in (c), so the task-relevant
structure surviving suppression is a small fraction of the recorded amplitude.}
\label{fig:nmf_decomp}
\end{figure}

Fig.~\ref{fig:nmf_decomp} illustrates this in the time domain for one epoch. The
recorded MI signal in (a) is closely mirrored by the resting-background
contribution in (b), and the residual in (c) retains only what the two do not
share. The near-sixfold amplitude drop, from $3.051$ and $2.986\,\mu$V to
$0.503\,\mu$V, exposes how thoroughly resting-type oscillations saturate the
recording and how small the surviving task-relevant component is. Amplitudes are
shown in the time domain for visualization, whereas the quantitative pipeline
applies the same projection to the band-limited power envelope.

\subsection{Invariant-Subspace Transition Tracking}

The transition tracker of \cite{b13} is adopted unchanged as a common readout at
every rank, so that shifts in detection quality reflect the residualisation step
and not a change of detector. For $K=0$ no suppression is applied and
$\mathbf{X}_{\mathrm{res}}=\mathbf{X}_e$, retaining the raw-EEG case solely as the
no-NMF baseline, whereas for $K\geq1$ the tracker reads the residual epoch of
Eqs.~\eqref{eq:proj}--\eqref{eq:resid}. \textbf{Operating on the NMF residual
rather than raw EEG is the modification introduced here.} A sliding window (256
samples, stride 10) traverses $\mathbf{X}_{\mathrm{res}}$, and within each window
$t$ a $7\!\times\!7$ Pearson correlation matrix $\mathbf{C}_{t}$ with
$C_t[i,j]=\mathrm{cov}(x_i,x_j)/[\sigma(x_i)\,\sigma(x_j)]$ is formed over the
seven residual channel series. Eigendecomposition
$\mathbf{C}_t=\mathbf{V}\boldsymbol{\Lambda}\mathbf{V}^{\top}$ furnishes the 6th
and 7th eigenvectors, the lowest-eigenvalue pair, which span the two-dimensional
invariant subspace $\mathbf{U}_t \in \mathbb{R}^{7\times 2}$. The principal angle
between consecutive subspaces gauges neural-state change through
Eq.~\eqref{eq:pa},
\begin{equation}
\theta_{t} = \cos^{-1}\!\left(\sigma_{\max}\!\left(
\mathbf{U}_{t-1}^{\top}\mathbf{U}_{t}\right)\right)
\label{eq:pa}
\end{equation}

where $\sigma_{\max}$ is the largest singular value. An abrupt rise in $\theta_t$
is read as a candidate brain-state transition near MI onset. A window is
designated a transition when $\theta_t > \mu+2\sigma$ of the pre-cue baseline,
where $k=2$ is a one-sided 95\% criterion ($\approx\!2.3\%$ per-window
false-positive rate \cite{altman1995}), in keeping with the $k\!\in\!\{1,2,3\}$
range validated for electrophysiological onset detection \cite{hodges1996} and
the $\alpha=0.05$ ERD convention \cite{graimann2002}.

\subsection{Evaluation Metrics}

The same four metrics were computed at every rank, holding detection occurrence
apart from transition strength so that NMF-induced changes register against the
no-NMF ($K=0$) baseline. The \textbf{Peak Detection Rate (PDR)} is the proportion of trials bearing
a PA peak above $\mu+2\sigma$ of the pre-cue baseline within the MI window
(0--4\,s post-cue). The \textbf{PA-Signal-to-Noise Ratio (PA-SNR)}, the ratio of
mean MI-window to mean baseline PA amplitude (reported as a multiplier and in
dB), captures transition \textit{saliency}. PDR records only occurrence, whereas PA-SNR,
prominence and PSLR quantify saliency, morphology and peak separation, which govern
detection once the threshold is fixed in advance from rest. \textbf{Pearson $r$} is the correlation between the PA series and
mu-band instantaneous power (Hilbert envelope at C3), where a negative value
accords with the expected anti-phase PA-ERD relationship. \textbf{Temporal alignment}
(Align.) is the percentage of detected mu-band PA peaks falling within an active
ERD interval (mu power below the pre-cue baseline) in the MI window, reported for
the mu band as the primary physiological reference.

ERD/ERS was computed at C3 as the percentage change in mu-band instantaneous
power relative to the mean pre-cue baseline ($-2$ to $0$\,s),
$\mathrm{ERD}(t)=100\,[P(t)-P_{bl}]/P_{bl}$, where $P(t)$ is the Hilbert-envelope
power smoothed with a 0.125\,s moving average (negative for ERD, positive for
ERS). C3 served both classes, overlying the contralateral hand area on right-hand
trials and abiding as a consistent sensorimotor reference. Fleeting ERS bursts,
in which mu power surges before sustained desynchronisation, may exceed $+100\%$
without computational error.
Each metric was computed per trial and averaged within subject, the subject
($n{=}9$) being the unit of generalisation, and the PA tracker was applied
separately to mu- and beta-filtered signals so each band's PDR, PA-SNR, and $r$
issue from same-band covariance. \textbf{Interpretation anchors} are
PDR~$>0.50$, weighed against the binomial null that one uniformly placed peak falls
in the 4\,s MI window of the 8\,s epoch with probability 0.5, PA-SNR~$>1.0\times$,
and $r<0$. Throughout, \textit{onset} denotes an onset-related neural-state
transition; absolute latency relative to physiological onset is not estimated here.
Formal permutation testing is reserved for future work.

\section{Results}

\begin{figure*}[tp]
\centering
\subfloat[]{\includegraphics[width=0.265\textwidth]{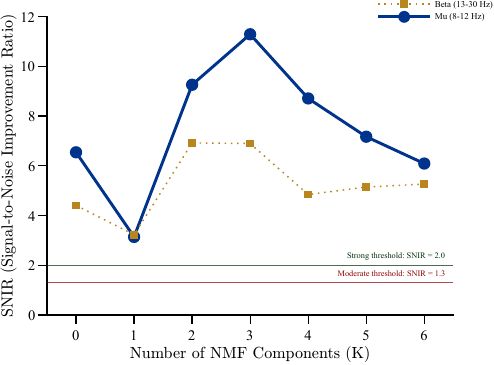}%
\label{fig:ksweep_snir}}\hfill
\subfloat[]{\includegraphics[width=0.265\textwidth]{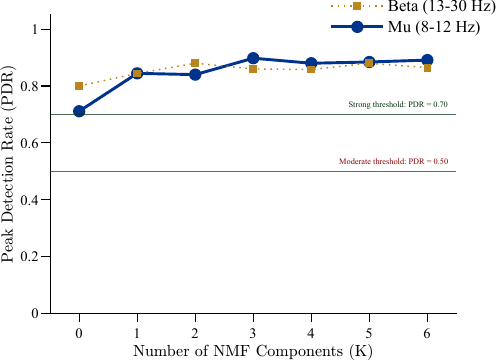}%
\label{fig:ksweep_pdr}}\hfill
\subfloat[]{\includegraphics[width=0.265\textwidth]{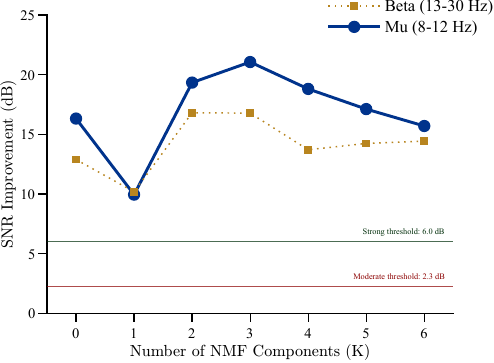}%
\label{fig:ksweep_snrdb}}
\caption{The variation in (a)~PA-SNR, (b)~PDR, and (c)~PA-SNR\,(dB) across
NMF rank $K$ for 144 trials and 9~subjects ($K=0$ = no-NMF baseline).}
\label{fig:ksweep}
\end{figure*}

\begin{figure*}[tp]
\centering
\subfloat[]{\includegraphics[height=0.20\textwidth]{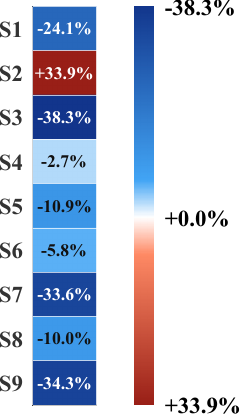}%
\label{fig:heatmap_muerd}}\hfill
\subfloat[]{\includegraphics[height=0.20\textwidth]{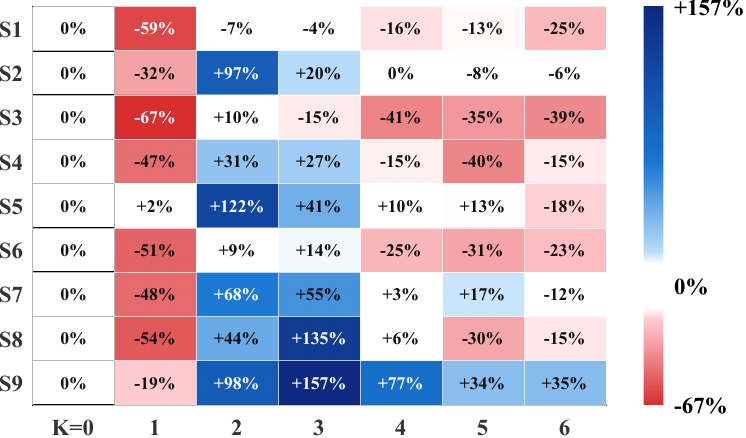}%
\label{fig:heatmap_snir}}\hfill
\subfloat[]{\includegraphics[height=0.20\textwidth]{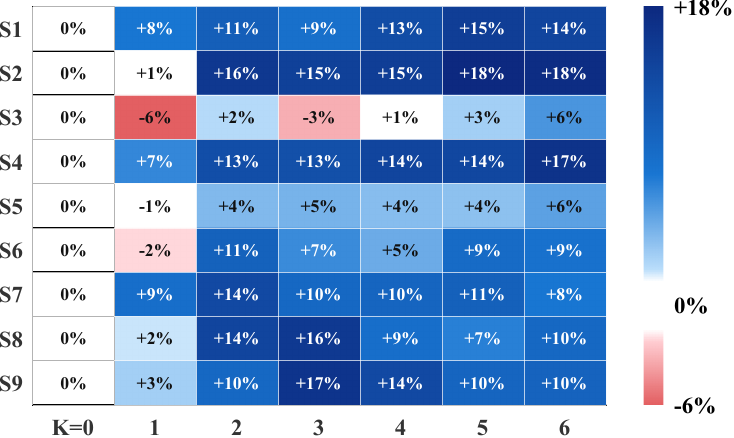}%
\label{fig:heatmap_pdr}}
\caption{Subject-wise variation in (a)~$\mu$-ERD\,\%, (b)~$\Delta$PA-SNR,
and (c)~$\Delta$PDR across NMF rank $K$ (columns $K=0$--$6$, rows S1--S9);
(b) and (c) are expressed relative to the $K=0$ baseline.}
\label{fig:heatmap}
\end{figure*}

\begin{figure*}[tp]
\centering
\subfloat[]{\includegraphics[width=0.265\textwidth]{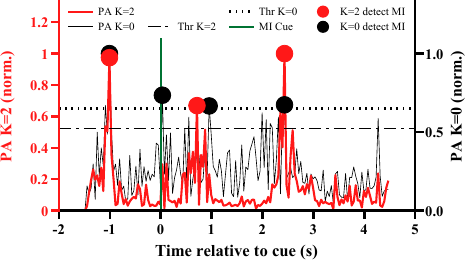}%
\label{fig:paerd_norm_s03t4}}\hfill
\subfloat[]{\includegraphics[width=0.265\textwidth]{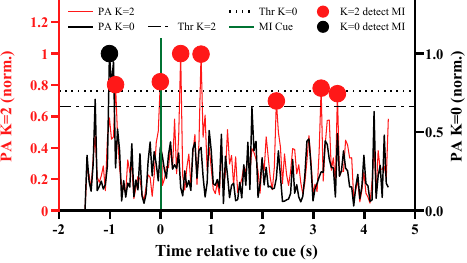}%
\label{fig:paerd_norm_s04t4}}\hfill
\subfloat[]{\includegraphics[width=0.265\textwidth]{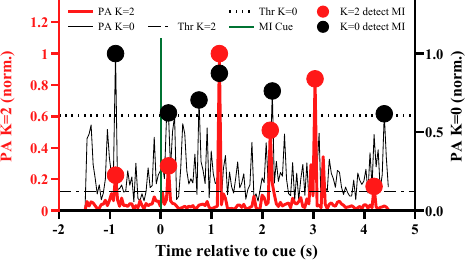}%
\label{fig:paerd_norm_s05t3}}\\[4pt]
\subfloat[]{\includegraphics[width=0.265\textwidth]{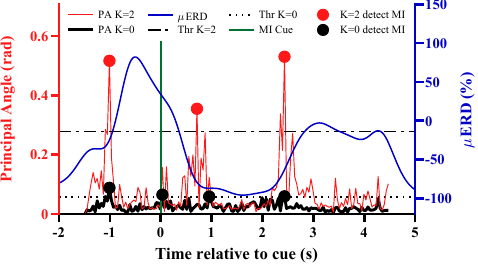}%
\label{fig:paerd_abs_s03t4}}\hfill
\subfloat[]{\includegraphics[width=0.265\textwidth]{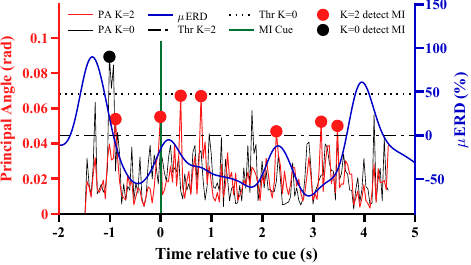}%
\label{fig:paerd_abs_s04t4}}\hfill
\subfloat[]{\includegraphics[width=0.265\textwidth]{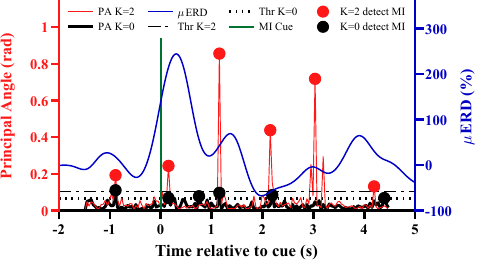}%
\label{fig:paerd_abs_s05t3}}
\caption{Effect of resting-state NMF residualisation on PA transition saliency. The no-NMF trace ($K=0$, black) serves only as the raw-EEG reference, whereas $K=2$ (red) is the residual-based PA trajectory after optimal background suppression. Top row (a)--(c), trial-wise normalized PA amplitude (rad), $K=2$ (left axis) and $K=0$ (right axis), for S03-T4, S04-T4, and S05-T3. Bottom row (d)--(f), absolute PA amplitude (rad, left axis) against $\mu$-ERD\,\% (blue, right axis) for the same trials.}
\label{fig:pa_erd}
\end{figure*}

At $K=0$ the raw-EEG PA tracker is sensitive but not selective, its
suprathreshold peaks strewn across the full epoch with only weak $\mu$-ERD
alignment (group Pearson $r$ between $-0.062$ and $-0.136$). This no-NMF case is
the reference against which the residual-based ranks are assessed below.

Fig.~\ref{fig:ksweep} displays the rank evaluation across both bands, nine subjects,
and 144 trials, with (a) $\mu$- and $\beta$-band PA-SNR versus $K$, (b) PDR, and
(c) PA-SNR in dB. Performance is \textbf{non-monotonic}, ascending to a
moderate-rank peak then receding, the primary quantitative finding. $\mu$-band
PA-SNR is $6.19\times$ (15.8\,dB) at $K=0$, falls to $3.44\times$ (10.7\,dB) at
$K=1$, \textit{below} baseline, then crests at $9.23\times$ (19.3\,dB) at $K=2$, a
49\% gain (Wilcoxon signed-rank $p=0.002$, all 9/9 subjects improving, bootstrap
95\% CI $[8.29\times,10.07\times]$). Because the same thresholding rule applies at
every rank, $\mu$-band PDR rises 10.1 points (78.8\% to 88.9\%), a 47.6\% reduction
in missed trials. The \textbf{$K=1$ paradox} accords with
rank-1 NMF stripping the single dominant mode and leaving a near-spherical residual
covariance that destabilizes the low-variance eigenvectors on which PA relies. Two
facts pin the failure on eigenvector destabilisation rather than signal
loss. First, the degradation is universal, all nine subjects dropping below their
own baseline at $K=1$, the five initialisations returning identical
estimates since rank-1 NMF converges to an essentially unique solution, whereas
$K\geq 2$ exhibits run-to-run variation (Wilcoxon $K=1$ vs $K=2$, $p=0.002$).
Second, physiological coupling is preserved at $K=1$, where PA-power Pearson
$r=-0.174$ is the strongest of any rank, so what collapses is peak saliency, not
the anti-phase relationship. In (b), $K=1$ PDR lingers near baseline (79.2\% vs
78.8\% at $K=0$) while PA-SNR sinks below baseline, so a PDR-only analysis would
overlook the degradation. This \textbf{PDR--PA-SNR dissociation} shows peak saliency,
not peak count, to be the right criterion for asynchronous onset detection. From
$K=4$ onward PA-SNR wanes as high-rank bases absorb MI-related covariance while PDR
plateaus near 89\%, and within $K\in\{2,3\}$ $\mu$-band PA-SNR varies by under
$1.2\times$, so rank choice there is not critical. The $\beta$-band traces mirror
this, cresting at $K=2$ ($6.07\times$, 15.7\,dB), a 63\% gain over the $\beta$
baseline $3.71\times$, with the $K=1$ paradox recurring at $3.30\times$. Both bands
optimise at $K=2$, so a single band-agnostic rank suffices and roughly two
background modes govern this montage.


\begin{table*}[!t]
\centering
\caption{Consolidated results across NMF rank $K$ (9 subjects, 144 trials each):
enhancement and detectability (Group~1), peak isolation (Group~2), and
a-priori rank prediction (Group~3), for the $\mu$ and $\beta$ bands.
Bold marks the best rank per metric.}
\label{tab:ksweep}
\fontsize{6.6pt}{7.6pt}\selectfont
\setlength{\tabcolsep}{2.2pt}
\renewcommand{\arraystretch}{1.05}
\begin{tabular}{c !{\vrule width 1pt} c c c c !{\vrule width 0.15pt} c c c c !{\vrule width 1pt} c c c !{\vrule width 0.15pt} c c c !{\vrule width 1pt} c c c c c c c c c !{\vrule width 0.15pt} c c c c c c c c c}
\toprule
& \multicolumn{8}{c!{\vrule width 1pt}}{\textbf{Group 1: Enhancement \& detectability}}
& \multicolumn{6}{c!{\vrule width 1pt}}{\textbf{Group 2: Peak isolation}}
& \multicolumn{18}{c}{\textbf{Group 3: A-priori rank prediction}} \\
\cmidrule[1pt]{2-33}
& \multicolumn{4}{c!{\vrule width 0.15pt}}{$\mu$ (8--12\,Hz)}
& \multicolumn{4}{c!{\vrule width 1pt}}{$\beta$ (13--30\,Hz)}
& \multicolumn{3}{c!{\vrule width 0.15pt}}{$\mu$}
& \multicolumn{3}{c!{\vrule width 1pt}}{$\beta$}
& \multicolumn{9}{c!{\vrule width 0.15pt}}{$\mu$ \textbf{EffRank}} & \multicolumn{9}{c}{$\beta$ \textbf{Var90}} \\
\cmidrule{2-5}\cmidrule{6-9}\cmidrule{10-12}\cmidrule{13-15}\cmidrule{16-24}\cmidrule{25-33}
$K$
& PA-SNR & PDR & $r$ & Align. & PA-SNR & PDR & $r$ & Align.
& Prom. & Sprs. & PSLR & Prom. & Sprs. & PSLR
& 1 & 2 & 3 & 4 & 5 & 6 & 7 & 8 & 9 & 1 & 2 & 3 & 4 & 5 & 6 & 7 & 8 & 9 \\
\midrule
0 & 6.19 & 78.8 & $-$0.09 & 53 & 3.71 & 86.7 & $-$0.07 & -- & 0.15 & 0.38 & 0.22 & 0.10 & 0.34 & $-$0.6 &  &  &  &  &  &  &  &  &  &  &  &  &  &  &  &  &  &  \\
1 & 3.44 & 79.2 & $-$0.17 & 59 & 3.30 & 90.1 & $-$0.12 & -- & 0.06 & 0.27 & 0.30 & 0.07 & 0.28 & 0.0 &  & \cellcolor{red!25}P &  &  &  &  &  &  &  &  & \cellcolor{red!25}P &  &  &  &  &  &  &  \\
\B{2} & \B{9.23} & 88.9 & $-$0.09 & \B{65} & \B{6.07} & 85.6 & $-$0.06 & -- & \B{0.38} & \B{0.53} & \B{3.2} & \B{0.25} & \B{0.40} & $-$0.3 & \cellcolor{green!25}TP & T & \cellcolor{green!25}TP & \cellcolor{green!25}TP & \cellcolor{green!25}TP & \cellcolor{green!25}TP & \cellcolor{red!25}P & \cellcolor{green!25}TP &  & \cellcolor{green!25}TP & T & \cellcolor{green!25}TP & \cellcolor{green!25}TP & \cellcolor{green!25}TP & T &  & \cellcolor{green!25}TP &  \\
3 & 8.05 & 88.9 & $-$0.08 & 64 & 5.92 & 88.2 & $-$0.06 & -- & 0.34 & 0.48 & 0.78 & 0.30 & 0.41 & $-$0.4 &  &  &  &  &  &  & T &  & \cellcolor{green!25}TP &  &  &  &  &  & \cellcolor{red!25}P & \cellcolor{green!25}TP &  & \cellcolor{green!25}TP \\
4 & 6.89 & 87.4 & $-$0.10 & 63 & 4.09 & 92.4 & $-$0.04 & -- & 0.28 & 0.46 & 0.54 & 0.10 & 0.35 & 0.2 &  &  &  &  &  &  &  &  &  &  &  &  &  &  &  &  &  &  \\
5 & 6.47 & 89.7 & $-$0.04 & 64 & 4.07 & 91.6 & $-$0.01 & -- & 0.25 & 0.45 & 0.19 & 0.10 & 0.35 & 0.2 &  &  &  &  &  &  &  &  &  &  &  &  &  &  &  &  &  &  \\
6 & 5.00 & 88.7 & $-$0.03 & 61 & 4.59 & 93.5 & $-$0.02 & -- & 0.12 & 0.39 & $-$0.29 & 0.09 & 0.38 & 0.5 &  &  &  &  &  &  &  &  &  &  &  &  &  &  &  &  &  &  \\
\textit{7} & \textit{1.00} & \textit{0} & -- & -- & \textit{1.00} & \textit{0} & -- & -- & -- & -- & -- & -- & -- & -- &  &  &  &  &  &  &  &  &  &  &  &  &  &  &  &  &  &  \\
\bottomrule
\end{tabular}
\end{table*}

Fig.~\ref{fig:heatmap} lays out subject-wise outcomes across nine subjects and seven
ranks, with (a) each subject's $\mu$-band ERD\% (MI-window power change relative
to the pre-cue baseline, averaged over 144 trials, computed from raw EEG
independent of NMF), (b) $\Delta$PA-SNR and (c) $\Delta$PDR relative to each
subject's own $K=0$ baseline. In (a), 8 of 9 subjects exhibit genuine
desynchronization, most marked in S3 ($-38.3\%$), S9 ($-34.3\%$), and S7
($-33.6\%$), whereas S2 exhibits \textbf{anomalous event-related synchronization}
($+33.9\%$) and serves as a self-consistent negative control. Subfigure (b) surfaces
the \textbf{$K=1$ failure mode per subject}, all nine beneath baseline at $K=1$
(drops $-24.4\%$ in S5 to $-65.0\%$ in S3), reversing at $K=2$ where all nine gain
over their own baseline ($+11.8\%$ in S1 to $+105.4\%$ in S7), confirming the
group optimum is not an averaging artifact. Subfigure (c) shows PDR at $K=1$ at or
above $K=0$ in 6 of 9 subjects even as PA-SNR declines, a subject-level
\textbf{PDR--PA-SNR dissociation} that renders peak count alone unreliable for rank
selection.

Fig.~\ref{fig:pa_erd} superimposes the per-trial PA at $K=0$ (black, dotted
threshold) and $K=2$ (red, dashed threshold): the top row (a)--(c) shows
\textbf{min-max normalized PA} for S03-T4, S04-T4, and S05-T3, the bottom row
(d)--(f) the same trials as \textbf{absolute PA} (rad, left axis) against
$\mu$-ERD\% (blue, right axis), spanning strong to weak desynchronizers
($\mu$-ERD $-38.3\%$ for S03, $-10.9\%$ for S05, $-2.7\%$ for S04). In the
normalized row the $K=2$ curve yields \textbf{tall, temporally isolated peaks
that clear the threshold by a wide margin}, whereas the $K=0$ trace is jagged,
scarcely exceeding the threshold and returning scattered detections across the
8\,s epoch. In the absolute row the $K=0$ trace stays compressed near zero while
$K=2$ discloses a pronounced \textbf{transition from a suppressed pre-cue baseline
to large post-cue peaks} of 0.4--0.6\,rad, the blue $\mu$-ERD\% curve confirming
these peaks coincide with genuine desynchronization. \textbf{NMF residualization
therefore reshapes the PA trajectory itself, not only its amplitude}. At group
level the PA-ERD alignment rose from $53.0\%$ at $K=0$ to $64.9\%$ at $K=2$, the
strongest desynchronizers attaining the highest alignment (S07 $76.7\%$,
S09 $71.7\%$, S03 $67.9\%$).

Peak sharpening in Fig.~\ref{fig:pa_erd} was quantified by three peak-isolation
measures over every detected PA peak across nine subjects and 144 trials in both
bands, reported in Group~2 of Table~\ref{tab:ksweep}. Local prominence (Prom.)
registers a peak's elevation above its lowest adjacent contour, Hoyer sparsity
(Sprs.) expresses the $L_1/L_2$ concentration of amplitude in the peak
neighbourhood \cite{hoyer2004}, and the peak-to-sidelobe ratio (PSLR) reports in
dB the margin to the nearest competitor. Each was evaluated under a fixed window and, in corroboration, over neighbourhoods
bounded at midpoints between consecutive suprathreshold peaks, the two concurring
on every optimum's direction. At $K=2$, mean $\mu$-band prominence rose 151\% over
$K=0$, Hoyer sparsity 39\%, and PSLR 3.0\,dB, all nine subjects bettering
prominence and sparsity (Wilcoxon $p\leq0.006$). In the $\beta$ band prominence
and sparsity likewise improved at $K=2$ ($p=0.004$), whereas $\beta$ PSLR displayed no
reliable change ($p=0.125$), so the sidelobe benefit is peculiar to the $\mu$
rhythm. Detected peaks rose roughly fivefold over the same interval, so the heightened
isolation reflects refined peak morphology, not survival of a few large events.
Beyond $K=2$ the measures fell away, $\mu$ PSLR nearing zero by $K=6$ as sidelobes
came to rival the principal peak. Background suppression thus both magnifies PA
peaks and renders them more solitary, the property on which threshold-based
asynchronous detection hinges. Across all subjects and 144 trials, $K=2$ lifted
PA-ERD alignment from $53.0\%$ to $64.9\%$ against a 50\% geometric chance
reference \cite{b3}, while S02 (ERS $+33.9\%$) posted the lowest alignment as
befits a synchronizer. Mean Pearson $r$ between PA and $\mu$-band power was
$-0.090$ at $K=2$, and a per-rank signed-rank test confirmed a reliably negative
correlation at every rank ($p\leq0.006$), so suppression sharpens saliency without
unsettling physiological coupling. $\mu$-band ERD persisted in 8 of 9 subjects
after residualization (mean $-20.0\%$, range $-2.7\%$ to $-38.3\%$), confirming
background subtraction does not efface the MI response. PA-SNR estimates stabilize
after about 30--50 trials, accounting for the shift in apparent $\mu$ optimum from
$K=3$ in the 5-trial analysis to $K=2$ at 144 trials. $\beta$-band PDR reached
93.5\% at $K=6$, the study maximum. Left- and right-hand MI differed by under 5\%
in PA-SNR at the optimal rank, betokening class-symmetric performance \cite{b4}.

ICA-based preprocessing failed to improve PA-SNR ($1.32\pm0.35\times$, beneath the
no-preprocessing baseline of $6.19\times$), consonant with resting and MI EEG
sharing sensorimotor sources and thereby violating the ICA independence assumption.

\subsection{A-Priori Rank Prediction}
For paralysed or locked-in users a rank evaluation requiring labeled MI trials is
impractical, so the rank must be settled beforehand from passively recorded rest.
The \textbf{effective rank}~\cite{b23} of the $7\times7$ resting power-envelope
covariance eigenspectrum,
$\mathrm{erank}=\exp(-\!\sum_i p_i\ln p_i)$ with $p_i=\lambda_i/\sum_j\lambda_j$,
was the predictor (Group~3 of Table~\ref{tab:ksweep}). Each Group~3 cell is marked
\textbf{T} at the experimentally optimal rank $K^\star$, \textbf{P} at the
predicted rank $\hat{K}$, and \textbf{TP} when the two coincide, so \textbf{TP}
denotes correct a-priori prediction. Rounded to the nearest integer, erank matched
$K^\star$ in 7/9 subjects (within one rank in all 9, group mode $K=2$). Because
$K^\star$ is dominated by $K=2$, a constant-rank rule also matches 7/9, while erank
additionally recovers the non-modal optimum of S09, so the agreement is reported as
exploratory rather than as a validated selector. Two
further estimators were appraised, the 90\% variance rule and the participation
ratio (4/9 exact for $\mu$). Recomputed on the resting $\beta$-band (13--30\,Hz)
covariance, the 90\% variance rule likewise matched $K^\star$ in 7/9 and is reported
as the $\beta$ subgroup. The two bands concur for 7/9, parting only at S06 ($\mu$
correct) and S09 ($\beta$ correct), so they are mildly complementary: the $\beta$
predictor recovers the $K=3$ optimum of S07 that $\mu$ misses, while $\mu$ is more
accurate on the $K=2$ majority. Resting spectra were markedly low-rank
($\lambda_2/\lambda_1<0.27$ throughout). Both falter on S02, whose spectrum is
essentially rank-1 ($\mathrm{erank}\!\approx\!1.4$), and neither resolves the
$K=2$ versus $K=3$ boundary, a limit of any rest-only estimator. MDL/AIC returned
$K=6$ uniformly (non-white floor violates sphericity) and MP/GD saturated at
$K=3$, yielding no per-subject discrimination.
The $\mu$-band effective rank and $\beta$-band variance rule together compose a
lightweight, calibration-free rank indicator needing no labeled trials, to be
validated out of sample.

\section{Discussion}

\textbf{PA-based MI-intention detection} employs PA as detector and NMF as enhancer.
The $K=0$ baseline tracks cue-related transitions but yields diffuse
background-driven peaks, establishing suppression as necessary. The rank evaluation
(Fig.~\ref{fig:ksweep}) lays bare a \textbf{rank-signal trade-off},
$K\!\in\!\{2,3\}$ removing the dominant resting modes and sharpening saliency while
$K\!\geq\!4$ over-subtracts as $\mathbf{W}\mathbf{W}^{\dagger}\!\to\!\mathbf{I}$
(Sec.~II-B). The \textbf{$K=1$ paradox} reflects a near-spherical residual
covariance destabilizing the low-variance eigenvectors, reproducible across both
bands and the 5- and 144-trial analyses.

\textbf{Subject-wise heat maps} (Fig.~\ref{fig:heatmap}b) bolster generalizability,
eight of nine subjects degrading at $K=1$ and $K\!\in\!\{2,3\}$ improvement
prevailing across the cohort, ruling out a group-average artifact. The
\textbf{PDR--PA-SNR dissociation} is pivotal, near-baseline PDR with sub-baseline
PA-SNR at $K=1$ showing peak count alone would miss the degradation. \textbf{Physiological grounding} ensues from the concentration of
$K=2$ peaks within the ERD window, the alignment rise from $53.0\%$ to $64.9\%$, the spread of peaks across the
0--4\,s window rather than the 100--300\,ms visual-evoked interval, the lowest
alignment in the ERS-dominant subject as a built-in negative control, and a reliably negative PA-power correlation at every rank
($p\leq0.006$). The peak-isolation gains, all at $K=2$, attest to structural
sharpening rather than amplitude rescaling.

\textbf{Novelty} relative to prior NMF-for-classification work
\cite{b9,b10,b11,b12} resides in enlisting rest-only NMF as a front end for PA-based onset
detection, modelling what ought to be absent rather than discriminative class
features, online-compatible by projection onto pre-learned $\mathbf{W}$,
subtraction, and PA tracking. The contribution is estimator- and application-level:
a rest-only, non-negativity-constrained background estimate applied to PA-based
transition tracking, not a new class of projection operator. Subspace subtraction in
EEG is established \cite{parra2005,uusitalo1997}, and rest-derived spatial filters
\cite{wang2012} and NMF-based removal of unwanted activity \cite{damon2013} are
related; because the background here is rectified, the suppression is not a
matched-rank orthogonal projection, and a matched-rank PCA/SVD comparison is planned.
Unlike self-supervised or deep decoders \cite{bendr,conformer}, which need large
corpora and heavy inference, the framework uses 60\,s of rest, no labels and
small-matrix inference, and is complementary to them. The \textbf{ICA control} above, which did not improve PA-SNR, comports with rest and
MI sharing sensorimotor sources and violating the independence assumption. NMF
sharpens transition geometry while supervised spatial filters exploit
class-conditional covariance, so the framework is best regarded as a
parallel-stream onset trigger alongside supervised classifiers.

\textbf{Complexity.} Offline NMF costs $O(CKTI)$ once per subject and band. Online
cost per window is a $7\!\times\!7$ correlation, a $7\!\times\!7$ eigendecomposition
and a $2\!\times\!2$ SVD, of order $3\times10^{5}$ multiply-accumulates per second at
a 40\,ms stride, independent of trial length.

\textbf{Limitations and future work.} The sole benchmark, BCI Competition IV
Dataset~2a with nine subjects, curbs generalizability and calls for independent
multi-cohort validation. Detection latency, continuous false-positive rate and threshold-swept operating
curves were not measured here; an extended pseudo-online study with
resting-calibrated thresholds, matched-rank PCA/SVD and NNLS baselines, and non-MI
and circular-shift surrogate controls will follow. Subject-wise consistency within
this cohort does not establish cross-session, cross-montage or cross-hardware
robustness, and rest-only calibration, valuable where labeled calibration is
impractical, remains to be demonstrated in closed-loop and patient cohorts. Pearson correlation captures only linear inter-channel relations, so replacing it
in the tracker with Phase Lag Index or Mutual Information may unveil richer
nonlinear dynamics. Inter-subject and inter-session variability motivates automated
rank selection through cross-validated PA-SNR maximization, and joint optimization
with a supervised classifier such as CSP+LDA could beget an end-to-end MI-BCI
pipeline.

\section{Conclusion}

This paper introduced subject-specific resting-state NMF background suppression
for enhancing latent motor-imagery transition dynamics in EEG. Learning an NMF
basis solely from rest and subtracting the estimated background from event-related
epochs raised mu-band transition PA-SNR by 49\% at $K=2$ ($9.23\times$,
19.3\,dB) over the no-NMF baseline, with a parallel 63\% gain in the beta band, uniformly across all nine subjects
(Wilcoxon $p=0.002$). A systematic evaluation over 144 trials and 9 subjects
disclosed a single non-monotonic optimum at $K=2$ shared by both bands and an
unexpected $K=1$ degradation ascribed to near-spherical residual covariance
destabilizing eigenvector tracking. Temporal alignment between detected PA peaks
and genuine $\mu$-ERD climbed from $53.0\%$ to $64.9\%$ against a $50\%$ geometric
chance reference, showing that suppression fortifies physiological grounding as
it sharpens saliency. The same suppression left PA peaks more sharply isolated in both bands, and the enhancement-optimal rank proved consistent with resting-state spectra alone, needing no labeled MI trials. Requiring no MI-labeled data, computationally lightweight,
and interpretable, the framework is a candidate preprocessing strategy for future online and
asynchronous evaluation. Closed-loop real-time validation on an independent dataset
remains future work.

\end{document}